\documentclass{article}

\usepackage{arxiv}   % arXiv preprint layout (drop-in arxiv.sty)

\usepackage[utf8]{inputenc}
\usepackage[T1]{fontenc}
\usepackage{hyperref}
\usepackage{url}
\usepackage{booktabs}
\usepackage{amsfonts}
\usepackage{amsmath}
\usepackage{amssymb}
\usepackage{nicefrac}
\usepackage{microtype}
\usepackage{graphicx}
\graphicspath{{figs/}}
\usepackage{xcolor}
\usepackage{multirow}

\hypersetup{
  colorlinks=true,
  linkcolor=blue,
  citecolor=blue,
  urlcolor=blue,
}

\title{One Map, Many Recipes: Configuration Dependence\\
in Training-Free PCA Localization}

\author{
  Ahmet Emin Yetkin\textsuperscript{1} \\
  Ahmet Haydar Ornek\textsuperscript{1} \\
  Murat Ceylan\textsuperscript{2} \\[0.5em]
  \textsuperscript{1}SADC Department, Huawei R\&D Turkey \\
  \textsuperscript{2}Department of Electrical and Electronics Engineering, \\
  Konya Technical University \\
  \texttt{\{ahmet.emin.yetkin\}@huawei.com} \\
}

\renewcommand{\headeright}{A Preprint}

\renewcommand{\shorttitle}{One Map, Many Recipes}

\date{December 10, 2026}

\begin{document}
\maketitle

\begin{abstract}
Principal component analysis of the last feature map of a frozen network is
widely used to obtain object localization maps without training. Although
methods of this kind are usually compared by name, they differ in a small number
of design choices that are rarely reported: the centering of the channels, the
rule by which the sign of the component is fixed, the number of retained
components and the feature scale. In this work, these choices are expressed
within a single implementation, of which EigenCAM and the HayCAM variants are
special cases, and are varied one at a time under a common protocol on seven
frozen backbones. It is found that the ranking between methods is determined by
the configuration rather than by the method itself: the previously reported
EigenCAM--HayCAM ordering is reversed or eliminated depending on the backbone,
and a fixed sign convention alone changes mean IoU by $-22.8$ to $+8.4$ points.
No improvement in localization is obtained on any backbone when more components
are retained, and a stronger classifier is not accompanied by a better map. The
same sensitivity is observed for the kernel-PCA variant. Multi-scale fusion is
also shown to be configuration-dependent: sign-aligned averaging, which performs
best on CUB, does not transfer to Pascal VOC, whereas element-wise \emph{max}
fusion is found to be the most consistently positive and threshold-stable
operator. It is therefore recommended that the sign rule, centering, layer and
threshold be stated explicitly in future reports.
\end{abstract}


% ===========================================================================
\section{Introduction}
\label{sec:intro}

A single idea underlies a whole family of training-free localization maps:
take the last feature map of a frozen network, of shape $C \times H \times W$,
and reduce its $C$ channels to one $H \times W$ importance map. Principal
component analysis (PCA) of the channels is the most common reduction. It
requires no labels, no gradients, and no retraining, and it is the standard way
to peek inside self-supervised vision transformers~\cite{caron2021dino,
oquab2023dinov2}.

Within this family, two methods are compared head-to-head in the literature.
\emph{EigenCAM}~\cite{muhammad2020eigen} projects the activations onto the
first singular vector. \emph{HayCAM}~\cite{ornek2022haycam} centers the
channels before PCA. In our earlier work, Ornek and
Ceylan~\cite{ornek2024cub} reported that on CUB-200-2011 with ResNet-18,
HayCAM reaches $41.95\%$ mean IoU while EigenCAM reaches $30.88\%$---an
eleven-point separation---under the configuration used in that study. Read
literally, that number suggests HayCAM is the stronger method on this task.

\paragraph{The open question.} These two methods share the same core. Both reduce
the feature map with a single principal direction. The centering-only variant of
HayCAM, HayCAM-J~\cite{ornek2024haycamj}, differs from EigenCAM \emph{only} in
\emph{centering} and in how the \emph{sign} of that direction is fixed; the
original HayCAM additionally fixes a larger $k$ and class weighting, which we
treat as separate knobs. A single
component's sign is mathematically arbitrary---flipping it inverts the map, and
since downstream box extraction keeps positive values, a flip can keep the
background instead of the object. Because the comparison was run under one fixed
choice of sign rule, threshold and preprocessing, the eleven-point separation is
a property of that \emph{configuration}. This raises a question that goes beyond
the two methods: for a training-free PCA map, \emph{what actually decides the
result?} Is it the named method, or the design choices---centering, sign, the
number of components, the reduction, the scale---that each method fixes
implicitly?

\paragraph{This paper.} We answer that question directly, and we treat the
HayCAM--EigenCAM comparison as the entry point rather than the whole study. We
build one implementation that covers the entire family---EigenCAM, HayCAM,
HayCAM-J~\cite{ornek2024haycamj} and HayCAM+~\cite{ornek2024haycamplus} are
special cases of a single parameterized map---and we measure, under one protocol,
which choices actually decide the outcome. We vary the design choices one at a
time across seven modern backbones spanning CNNs, plain ViTs and hierarchical
ViTs, we add a fourth (kernel) reduction, and we test whether multi-scale fusion
can restore a stable recipe on a second dataset (Pascal VOC), under four metrics
and a box-threshold sweep.

\paragraph{Findings.} Four results stand out.
\begin{enumerate}
  \item \textbf{The comparison changes with the backbone.} The
  ``HayCAM-J $>$ EigenCAM'' ordering observed on ResNet-18 does not hold in
  general. On ResNet-18 and ResNet-50, EigenCAM is ahead by $5.9$ and $6.8$
  points; on Swin-Tiny by $3.8$. HayCAM-J is ahead on DeiT-Small and ViT-Base, by
  $6.4$ and $14.0$ points, while ConvNeXt-Tiny and ViT-Tiny are effectively
  ties (within $0.1$ point). The winner is decided by the backbone, not by a
  fixed property of the method.
  \item \textbf{Sign and centering dominate.} Forcing a single fixed sign rule
  shifts mean IoU by between $-22.8$ and $+8.4$ points across the two map types
  and seven backbones. No fixed
  rule is optimal for all backbones. Centering alone accounts for up to
  $14$ points (ViT-Base).
  \item \textbf{More components reduce localization.} On every backbone,
  $k=1$ matches or beats $k=2$ and $k=5$, and a finer sweep on ResNet-18 shows a
  monotone decline up to $k=100$ including the dynamic-$k$ ($90\%$ variance)
  rule of HayCAM+, so extra components do not capture more of the object.
  \item \textbf{Multi-scale fusion is not a way out.} Fusing the last three
  stages can improve most backbones, but the winning aggregation is
  itself configuration-dependent: the CUB winner (sign-aligned averaging) does
  not transfer to Pascal VOC, and element-wise \emph{max} is the most
  consistently positive and threshold-stable operator---at the cost of a worse
  MaxBoxAccV2. Fusion does not rescue small objects.
\end{enumerate}

The contribution is a clear, reproducible answer: \emph{a training-free PCA map
is decided by its configuration, not by the method name, and which method ranks
first is a property of that configuration.}

% ===========================================================================
\section{Related Work}
\label{sec:related}

\paragraph{Gradient-based class activation maps.} CAM~\cite{zhou2016cam} uses the
classifier's weights over global-pooled features to localize the evidence for a
prediction. Grad-CAM~\cite{selvaraju2017gradcam} removes the architectural
constraint by weighting activations with the gradient of the class score, and a
line of refinements improves its spatial fidelity: Grad-CAM++~\cite{chattopadhay2018gradcampp}
reweights gradients for multiple instances, Score-CAM~\cite{wang2020scorecam}
drops gradients for a perturbation-based score, and LayerCAM~\cite{jiang2021layercam}
uses element-wise positive gradients to capture finer detail. These maps are
class-discriminative but require labels or gradients. The PCA family we study is
complementary: it is gradient-free, class-agnostic and needs no retraining, at
the cost of the class discrimination those methods provide.

\paragraph{PCA and gradient-free localization maps.} Eigen-CAM~\cite{muhammad2020eigen}
takes the first principal component of the activations. HayCAM~\cite{ornek2022haycam}
centers before PCA and combines the top $k$ components ($k=19$) with the
classifier's weights. HayCAM-J~\cite{ornek2024haycamj} drops the class weights
and keeps one component, and HayCAM+~\cite{ornek2024haycamplus} chooses $k$
dynamically to explain $90\%$ of the variance and sums the components. A more
recent member of the same family, KPCA-CAM~\cite{karmaniv2024kpca}, replaces the
linear reduction with a kernel PCA and is therefore the closest external method
to ours; we include it as a fourth reduction in our sweep (Section~\ref{sec:results})
and find that it inherits the same configuration sensitivity. Related
gradient-free reductions include PCA-based saliency for CNNs and the
decomposition-based SVD-Fusion CAM~\cite{svdfusion2026}, whose recent study
independently observes that a singular vector is defined only up to sign and
that discarding the sign can collapse a map---a finding that agrees with the
sign sensitivity we isolate here. We show all of these are points in one
parameter space (Section~\ref{sec:method}).

\paragraph{Ensemble and meta-CAM methods.} A separate line combines several
maps rather than choosing one reduction. Ensemble and meta-CAM
approaches~\cite{metacam2023} aggregate the outputs of multiple CAM variants to
stabilize a single explanation. Such methods sit at a different level of
abstraction from our study: they average across members, which tends to cancel
exactly the per-map sign and centering variance we isolate. We therefore do not
treat them as a fifth reduction in the PCA family; we note that ensembling is one
way to mask, rather than resolve, the configuration dependence we report, and we
leave its effect on the sign/centering sensitivity to future work.

\paragraph{Weakly supervised localization evaluation.}
Choe et al.~\cite{choe2020evaluate} show that weakly supervised localization is
routinely evaluated without trivial baselines and with metrics that reward
large boxes. They introduce MaxBoxAccV2 and GT-known Loc, and a held-out split.
Follow-up work continues to refine the protocol, for example a realistic
evaluation protocol that studies noisy ground truth and a principled
hyperparameter search~\cite{bae2024realistic}, and recent WSOL methods report
MaxBoxAccV2 as the primary metric~\cite{pro2sam2025}. Our protocol follows this
line where applicable; the earlier HayCAM evaluations used mean IoU at a fixed
threshold, which we retain here for comparability.

\paragraph{Object discovery.} LOST~\cite{simeoni2021lost} and
TokenCut~\cite{wang2022tokencut} discover objects in self-supervised ViTs
without labels and are the natural comparators for PCA maps. TokenCut builds a
graph on DINO tokens and cuts it with a normalized-cut objective, reaching
$68.8\%$ on VOC07; DINOv2~\cite{oquab2023dinov2} extends this style of
self-supervised feature to stronger backbones. We do not compare against these
methods here; this is a self-contained measurement of the PCA family, and the
comparison is left to a fuller study.

\paragraph{Sign ambiguity and centering as design choices.} The sign of a
principal or singular vector is mathematically arbitrary, so every PCA-based map
must dispose of it. Two conventions are common and are purely algorithmic
choices: keep the raw component, or orient the component so that it agrees in
sign with a reference map, such as the channel sum or the activation norm.
Centering is a second silent choice: raw SVD without centering is not PCA, yet
EigenCAM omits it. Neither the sign rule nor the centering choice is stated in
the HayCAM papers. This silent divergence is exactly what our ablation isolates,
and it connects to a broader reproducibility concern in saliency
evaluation~\cite{poppi2021revisiting}.

% ===========================================================================
\section{Method}
\label{sec:method}

\subsection{The unified PCA map}

Let $A \in \mathbb{R}^{C \times H \times W}$ be the last feature map of a
frozen backbone, flattened spatially to $A \in \mathbb{R}^{C \times N}$ with
$N = HW$. A PCA-family map is defined by four choices, which we expose as
parameters:

\begin{itemize}
  \item \textbf{Centering} $\in \{\text{none}, \text{per-image},
  \text{dataset}\}$: subtract the per-channel mean over the image, over the
  dataset, or nothing. Plain SVD without centering is not PCA.
  \item \textbf{Sign rule}: how to orient the resulting component(s). We test
  raw SVD, agree-with-channel-sum, strongest-value-positive,
  agree-with-activation-norm, class-weights, border prior, and
  smaller-region-is-object.
  \item \textbf{Number of components} $k$: an integer, or the dynamic
  $90\%$-variance rule.
  \item \textbf{Weighting} $\in \{\text{ones}, \text{class weights}\}$: how
  components are combined when $k > 1$.
\end{itemize}

Given these, the map is
\begin{equation}
  A' = \mathrm{center}(A), \qquad A' = U \Sigma V^\top,
\end{equation}
\begin{equation}
  m = \mathrm{sign}\!\Big(\textstyle\sum_{i=1}^{k} w_i \, V_i\Big) \in \mathbb{R}^{N},
  \quad m \rightarrow \mathbb{R}^{H \times W},
\end{equation}
where $V_i$ are right-singular vectors, $w_i$ are the weighting, and
$\mathrm{sign}(\cdot)$ applies the chosen rule. Box extraction then thresholds
the normalized map and keeps the largest connected component (or the union of
all supra-threshold pixels).

\begin{figure}[t]
\centering
\includegraphics[width=\linewidth]{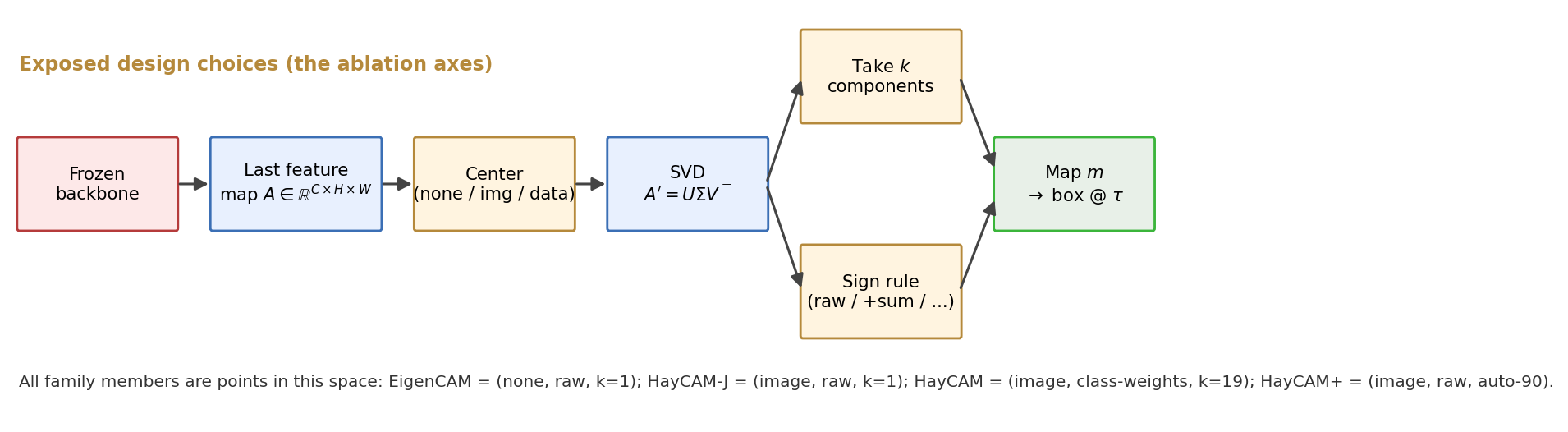}
\caption{The unified PCA-map pipeline. A frozen backbone produces the last
feature map $A$; the map is centered, decomposed by SVD, reduced to $k$
components, and oriented by a sign rule before thresholding. The highlighted
stages (centering, sign, $k$) are the design choices that the literature leaves
implicit and that this paper varies one at a time.}
\label{fig:pipeline}
\end{figure}

\paragraph{The family as special cases.} EigenCAM is (no centering, raw sign,
$k{=}1$). HayCAM-J is (per-image centering, raw sign, $k{=}1$), the same math
as EigenCAM up to centering. HayCAM (2022) is (per-image centering,
class-weights, $k{=}19$). HayCAM+ is (per-image centering, raw sign,
$k{=}\text{auto}90$). This unification is what lets us vary one axis at a time
and attribute the result to a cause. Table~\ref{tab:family} lists the members as
coordinates in this space.

\begin{table}[t]
\centering
\caption{The PCA family as points in the design space of
Figure~\ref{fig:pipeline}. The only differences between the members are the
centering choice, the sign rule, and the number of components $k$.}
\label{tab:family}
\begin{tabular}{llccc}
\toprule
Method & Centering & Sign rule & $k$ & Class-aware \\
\midrule
EigenCAM~\cite{muhammad2020eigen}      & none      & raw           & 1   & no \\
HayCAM-J~\cite{ornek2024haycamj}       & per-image & raw           & 1   & no \\
HayCAM~\cite{ornek2022haycam}          & per-image & class-weights & 19  & yes \\
HayCAM+~\cite{ornek2024haycamplus}     & per-image & raw           & auto-90 & no \\
\bottomrule
\end{tabular}
\end{table}

\subsection{Protocol}

\paragraph{Data.} CUB-200-2011~\cite{wah2011cub}, the official split
(5{,}994 train / 5{,}794 test), 200 classes. Images are resized to $256$,
center-cropped to $224$, and normalized with ImageNet statistics. Ground-truth
boxes from \texttt{bounding\_boxes.txt} are transformed with the same geometry
so they stay aligned with the input and the feature grid. For the cross-dataset
test (Section~\ref{sec:fusion}) we use the Pascal VOC 2007 test set
(4{,}952 images); the scored object is the largest annotated box in each image,
transformed with the identical geometry. VOC contains a substantial small-object
population ($675$ boxes below $10\%$ of the frame), which CUB lacks. For the
size-stratified analysis (Section~\ref{sec:fusion}) we bin ground-truth boxes by
their fraction of the frame area: \emph{small} below $0.10$, \emph{medium}
between $0.10$ and $0.30$, and \emph{large} at or above $0.30$.

\paragraph{Backbones.} Seven frozen backbones from \texttt{timm}, spanning
three families: CNNs (ResNet-18, ResNet-50), a modern CNN (ConvNeXt-Tiny),
plain ViTs (ViT-Tiny, DeiT-Small, ViT-Base), and a hierarchical ViT
(Swin-Tiny). Weights are ImageNet-pretrained. The last feature map is taken
from \texttt{forward\_features} (for ResNet this is post-BN/ReLU); ViT patch
tokens are reshaped to an $h \times w$ grid. Feature grids range from $7\times7$
to $14\times14$.

\paragraph{Classifier head.} Each frozen backbone gets a linear 200-way head
trained for 30 epochs (SGD, momentum $0.9$, lr $10^{-3}$, weight decay
$10^{-4}$) on L2-normalized global-pooled features. The head is used only for
the class-weighted variants; class-agnostic maps ignore it. Test accuracies
range from $0.23$ (ViT-Tiny) to $0.77$ (ViT-Base).

\paragraph{Metric.} Our primary metric is mean IoU between the predicted box and
the ground-truth box at a fixed map threshold of $0.5$---the metric used in our
earlier HayCAM evaluations, kept for comparability. For the fusion study
(Section~\ref{sec:fusion}) we additionally report MaxBoxAccV2 at IoU thresholds
$0.3$, $0.5$ and $0.7$, and GT-known Loc at $0.5$~\cite{choe2020evaluate}, and we
sweep the box threshold from $0.2$ to $0.8$ to test threshold sensitivity.

\paragraph{Reproducibility.} Each reported number corresponds to exactly one
configuration, stated in the table caption or text.

% ===========================================================================
\section{Experiments and Results}
\label{sec:results}

\subsection{Revisiting the CUB comparison}

We first revisit the original setup: ResNet-18, the official CUB split, a linear
head, mean IoU. Table~\ref{tab:repro} gives the result.

\begin{table}[t]
\centering
\caption{The HayCAM--EigenCAM CUB comparison revisited (ResNet-18, mean IoU).
Under our unified protocol the ordering reverses: EigenCAM is ahead, whereas the
original study found HayCAM-J ahead. The gap is driven by the definition of the
``last feature map'' and by preprocessing, not by the projection itself.}
\label{tab:repro}
\begin{tabular}{lcc}
\toprule
Variant & Our IoU & Prior~\cite{ornek2024cub} \\
\midrule
EigenCAM (no centering, raw sign, $k{=}1$)      & $0.523$ & $0.309$ \\
HayCAM-J (per-image centering, raw sign, $k{=}1$) & $0.464$ & $0.420$ \\
\midrule
Separation (EigenCAM $-$ HayCAM-J)              & $+5.9$ pts & $-11.1$ pts \\
\bottomrule
\end{tabular}
\end{table}

Under our unified protocol, which fixes the ``last feature map'' to the
post-ReLU output of the backbone, EigenCAM is ahead of HayCAM-J on ResNet-18---a
reversal of the originally reported ordering. Because this definitional choice,
together with the preprocessing it implies, shifts the ResNet-18 separation from
$-11.1$ to $+5.9$ points (a $17$-point swing), we treat the
``last feature map'' itself as one more hidden design choice, and we hold it
fixed for the rest of the study. This is the reference point from which we vary
one axis at a time.

\subsection{The ordering changes with the backbone}

We now run the same comparison across all seven backbones.
Table~\ref{tab:sweep} reports the result.

\begin{table}[t]
\centering
\caption{Mean IoU on CUB-200-2011 across seven frozen backbones. The
EigenCAM--HayCAM separation (column $\Delta$) is small and backbone-dependent:
EigenCAM is ahead on the ResNets and Swin, HayCAM on DeiT-Small and ViT-Base,
while ConvNeXt-Tiny and ViT-Tiny are effectively ties. KPCA-CAM (the kernel-PCA
variant) is shown for reference; it does not dominate either linear method.
Feature grids and head accuracy are shown for context. KPCA-CAM numbers use a
fixed $500$-image subsample (see text).}
\label{tab:sweep}
\small
\begin{tabular}{llccccc}
\toprule
Backbone & Grid & Acc. & EigenCAM & HayCAM-J & KPCA-CAM & $\Delta$ \\
\midrule
ResNet-18     & $7{\times}7$   & $0.40$ & $\mathbf{0.523}$ & $0.464$ & $0.361$ & $+5.9$ \\
ResNet-50     & $7{\times}7$   & $0.59$ & $\mathbf{0.523}$ & $0.456$ & $0.395$ & $+6.8$ \\
ConvNeXt-T    & $7{\times}7$   & $0.58$ & $0.469$ & $\mathbf{0.471}$ & $0.425$ & $-0.1$ \\
ViT-Tiny      & $14{\times}14$ & $0.23$ & $\mathbf{0.508}$ & $0.507$ & $0.441$ & $+0.1$ \\
DeiT-Small    & $14{\times}14$ & $0.52$ & $0.445$ & $0.509$ & $\mathbf{0.514}$ & $-6.4$ \\
ViT-Base      & $14{\times}14$ & $0.77$ & $0.424$ & $0.565$ & $\mathbf{0.566}$ & $-14.0$ \\
Swin-Tiny     & $7{\times}7$   & $0.61$ & $\mathbf{0.494}$ & $0.456$ & $0.462$ & $+3.8$ \\
\bottomrule
\end{tabular}
\end{table}

The ordering is not a fixed property of the methods. On ResNet-18---the
backbone of the original study---EigenCAM is ahead by $5.9$ points; on
ResNet-50 by $6.8$; on Swin-Tiny by $3.8$. HayCAM is ahead on DeiT-Small
($6.4$ points) and ViT-Base ($14.0$), while on ConvNeXt-Tiny and ViT-Tiny the
two are within $0.1$ point---a tie. Which method ranks first is decided by the
backbone, not by the method. Adding the kernel-PCA variant does not change this
picture: KPCA-CAM is the strongest method only on DeiT-Small and ViT-Base,
and on every backbone its ranking relative to the two linear methods is again
backbone-dependent.

\subsection{Qualitative view across methods and backbones}

\begin{figure}[t]
\centering
\includegraphics[width=0.92\linewidth]{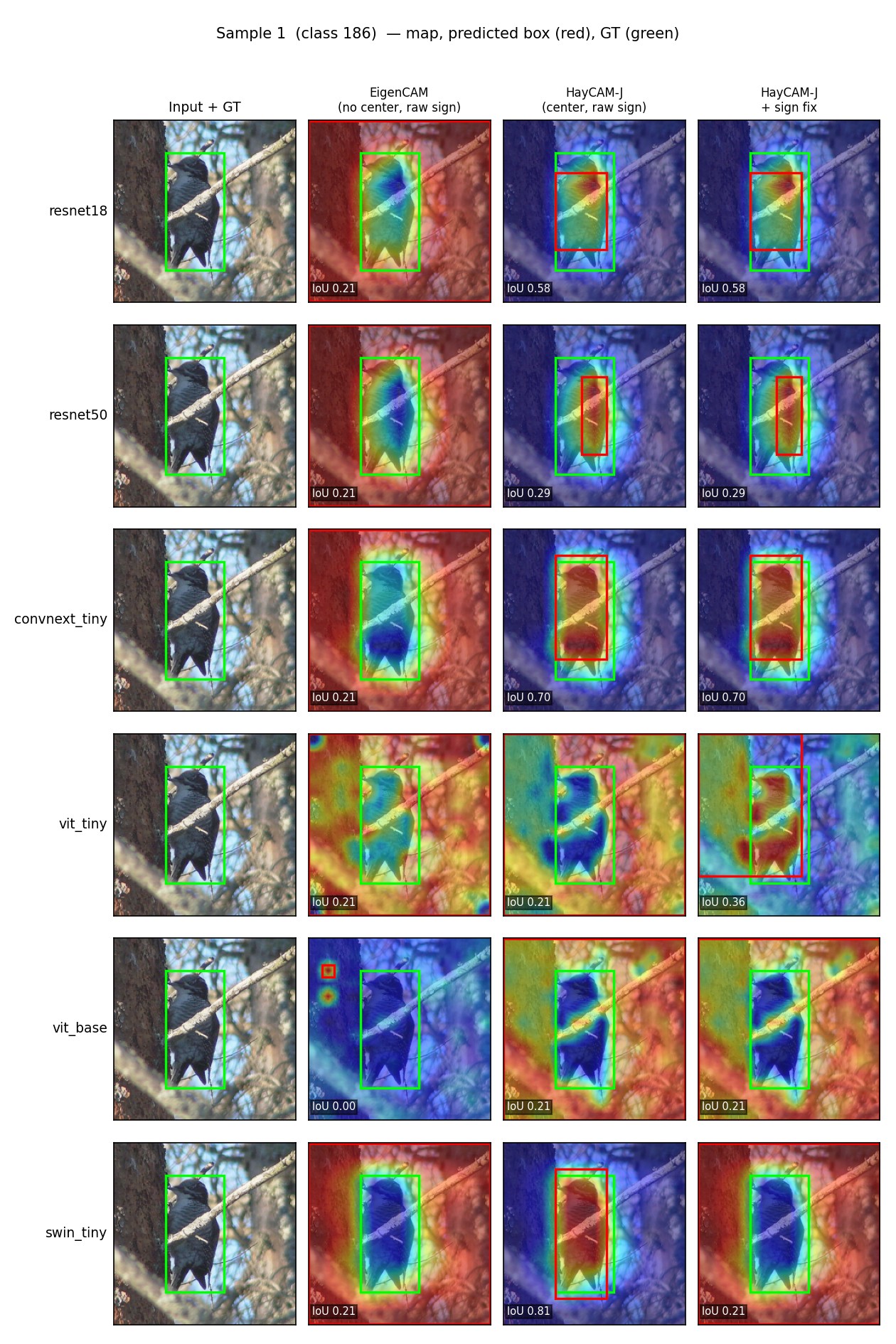}
\caption{Qualitative maps on a CUB test image. Rows are frozen backbones
(ResNet-18, ResNet-50, ConvNeXt-T, ViT-Tiny, ViT-Base, Swin-Tiny; DeiT-Small is
omitted for space, and its maps follow the ViT-family pattern); columns are
the input with the ground-truth box (green), EigenCAM (no centering, raw sign),
HayCAM-J (centering, raw sign), and HayCAM-J with a sign fix. The predicted box
(red) and its IoU are overlaid. Here EigenCAM spreads over the background while
HayCAM-J localizes the object.}
\label{fig:qual1}
\end{figure}

\begin{figure}[t]
\centering
\includegraphics[width=0.92\linewidth]{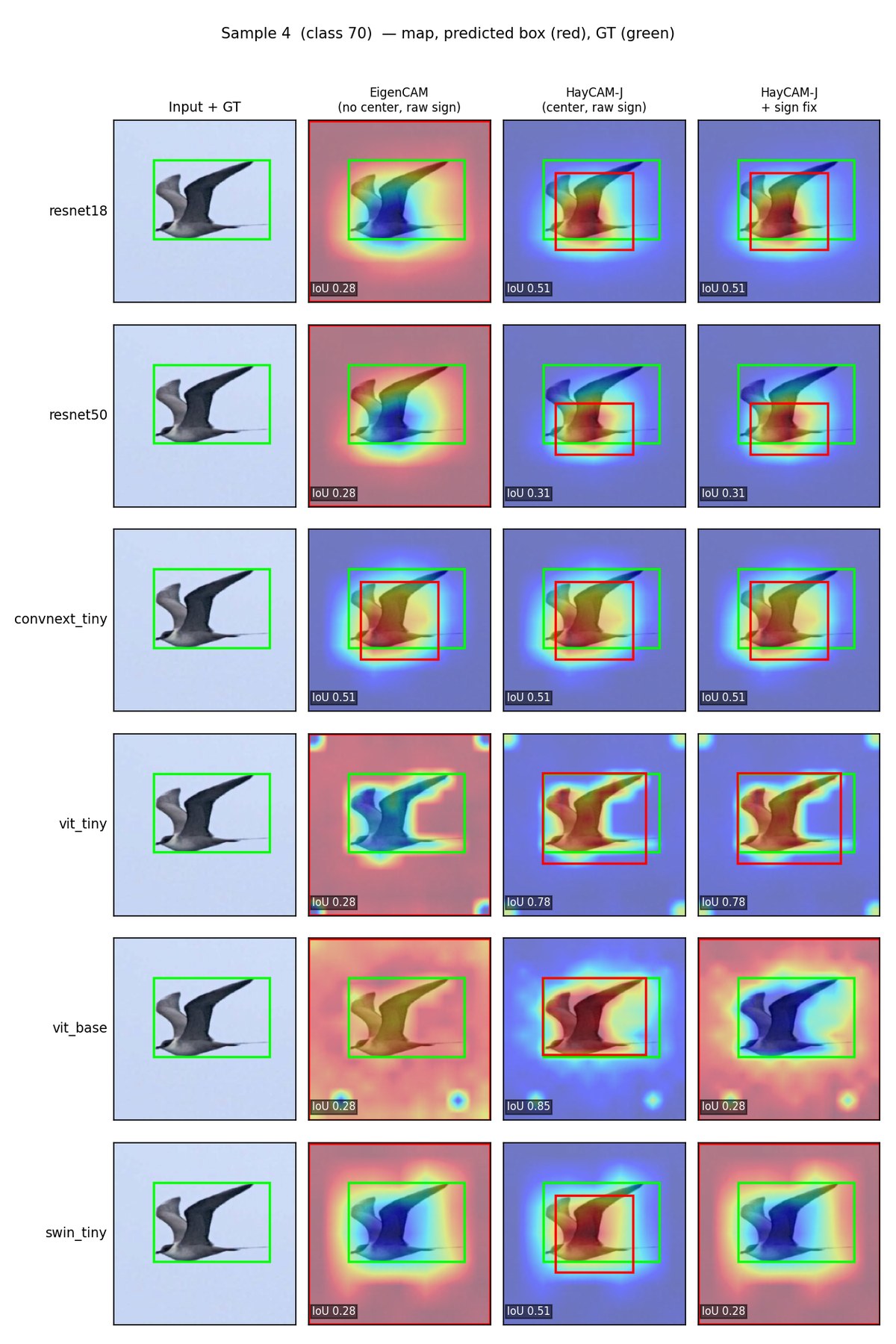}
\caption{A second CUB test image, chosen by the same disagreement criterion.
Here the ordering and the effect of the sign fix differ from
Figure~\ref{fig:qual1}, illustrating that neither the method ranking nor the
best sign rule is fixed across backbones.}
\label{fig:qual2}
\end{figure}

Figures~\ref{fig:qual1} and~\ref{fig:qual2} show the maps themselves on two test
images chosen because the methods disagree most strongly on them (selected by
maximum EigenCAM--HayCAM-J IoU difference over a probe set, with near-full-frame
objects excluded so the comparison is about the map and not box size). Rows are
backbones, columns are the input and the three variants. The disagreement is
visible: on Figure~\ref{fig:qual1} HayCAM-J produces a tight object box where
EigenCAM's raw map spreads over the background, while on Figure~\ref{fig:qual2}
the sign fix that would help one backbone degrades another. The maps are the
same computation throughout; only centering, sign and the backbone change.

\subsection{Sign and centering dominate}

Table~\ref{tab:sign} isolates the two hidden choices. Forcing a single fixed
sign rule (agree-with-channel-sum) moves mean IoU by between $-22.8$ and $+8.4$
points across the two map types and seven backbones: it helps on ViT-Tiny and
Swin-Tiny but degrades the map on the remaining five backbones.

\begin{table}[t]
\centering
\caption{Effect of forcing one fixed sign rule (channel-sum) on the raw map.
A rule that helps Swin-Tiny and ViT-Tiny destroys ResNet-18, ResNet-50 and
ViT-Base: no fixed convention is optimal across backbones.}
\label{tab:sign}
\begin{tabular}{lcccc}
\toprule
 & \multicolumn{2}{c}{HayCAM-J} & \multicolumn{2}{c}{EigenCAM} \\
\cmidrule(lr){2-3}\cmidrule(lr){4-5}
Backbone & raw & +sign fix & raw & +sign fix \\
\midrule
ResNet-18  & $0.464$ & $0.258$ & $0.523$ & $0.295$ \\
ResNet-50  & $0.456$ & $0.322$ & $0.523$ & $0.347$ \\
ConvNeXt-T & $0.471$ & $0.432$ & $0.469$ & $0.461$ \\
ViT-Tiny   & $0.507$ & $0.591$ & $0.508$ & $0.515$ \\
DeiT-Small & $0.509$ & $0.427$ & $0.445$ & $0.358$ \\
ViT-Base   & $0.565$ & $0.440$ & $0.424$ & $0.197$ \\
Swin-Tiny  & $0.456$ & $0.518$ & $0.494$ & $0.510$ \\
\bottomrule
\end{tabular}
\end{table}

Separately, on ResNet-18, removing centering (EigenCAM) \emph{gains} about six
points relative to keeping it (HayCAM-J): $0.523$ versus $0.464$. Centering is
therefore not uniformly beneficial---its effect, like the sign rule, is decided
by the backbone, and in this configuration it happens to hurt.

\begin{figure}[t]
\centering
\includegraphics[width=\linewidth]{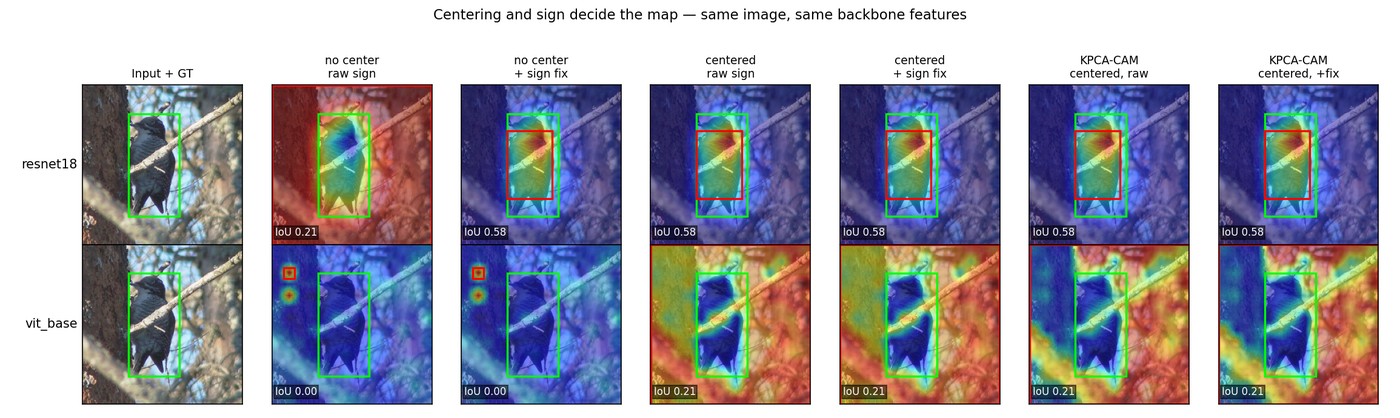}
\caption{The two hidden choices made visible on a single image and its feature
map. Columns vary centering and the sign rule; rows are two backbones. The same
features give a tight object box or a background-dominated map depending only on
these choices, and the sign fix helps one backbone while hurting the other---the
effect the aggregate tables measure.}
\label{fig:signcenter}
\end{figure}

\subsection{More components reduce localization}

Table~\ref{tab:k} varies the number of components with centering fixed. On
every backbone, $k=1$ matches or beats $k \in \{2,5\}$, so extra components do
not capture more of the object. The decline continues for larger $k$---on
ResNet-18, mean IoU falls from $0.464$ at $k{=}1$ to $0.343$ at $k{=}50$ and
$k{=}100$---with the exception of the dynamic-$k$ rule (HayCAM+, $k$ chosen to
cover $90\%$ of variance), which lands at $0.435$ and so does not follow the
fixed-$k$ trend.

\begin{table}[t]
\centering
\caption{Number of components (per-image centering, raw sign). $k=1$ is best on
every backbone tested; adding fixed components reduces mean IoU.}
\label{tab:k}
\begin{tabular}{lccc}
\toprule
Backbone & $k{=}1$ & $k{=}2$ & $k{=}5$ \\
\midrule
ResNet-18  & $\mathbf{0.464}$ & $0.452$ & $0.446$ \\
ResNet-50  & $\mathbf{0.456}$ & $0.425$ & $0.412$ \\
ConvNeXt-T & $\mathbf{0.471}$ & $0.413$ & $0.408$ \\
ViT-Tiny   & $\mathbf{0.507}$ & $0.461$ & $0.446$ \\
DeiT-Small & $\mathbf{0.509}$ & $0.462$ & $0.457$ \\
ViT-Base   & $\mathbf{0.565}$ & $0.432$ & $0.395$ \\
Swin-Tiny  & $\mathbf{0.456}$ & $0.425$ & $0.393$ \\
\bottomrule
\end{tabular}
\end{table}

\subsection{The kernel variant inherits the same sensitivity}
\label{sec:kpca}

The reductions above are all linear: a single SVD of the channels. The closest
external method, KPCA-CAM~\cite{karmaniv2024kpca}, replaces that SVD with a
kernel PCA of the same channels and is the natural stress test of our claim---if
the configuration dependence were specific to the linear reduction, the kernel
variant would not share it. We add KPCA-CAM as a fourth reduction to the same
sweep. To stay inside a single protocol we fix the RBF bandwidth at
$\gamma = 1/C$ and do not tune it; centering and sign are left as the same two
knobs.

\begin{figure}[t]
\centering
\includegraphics[width=0.98\linewidth]{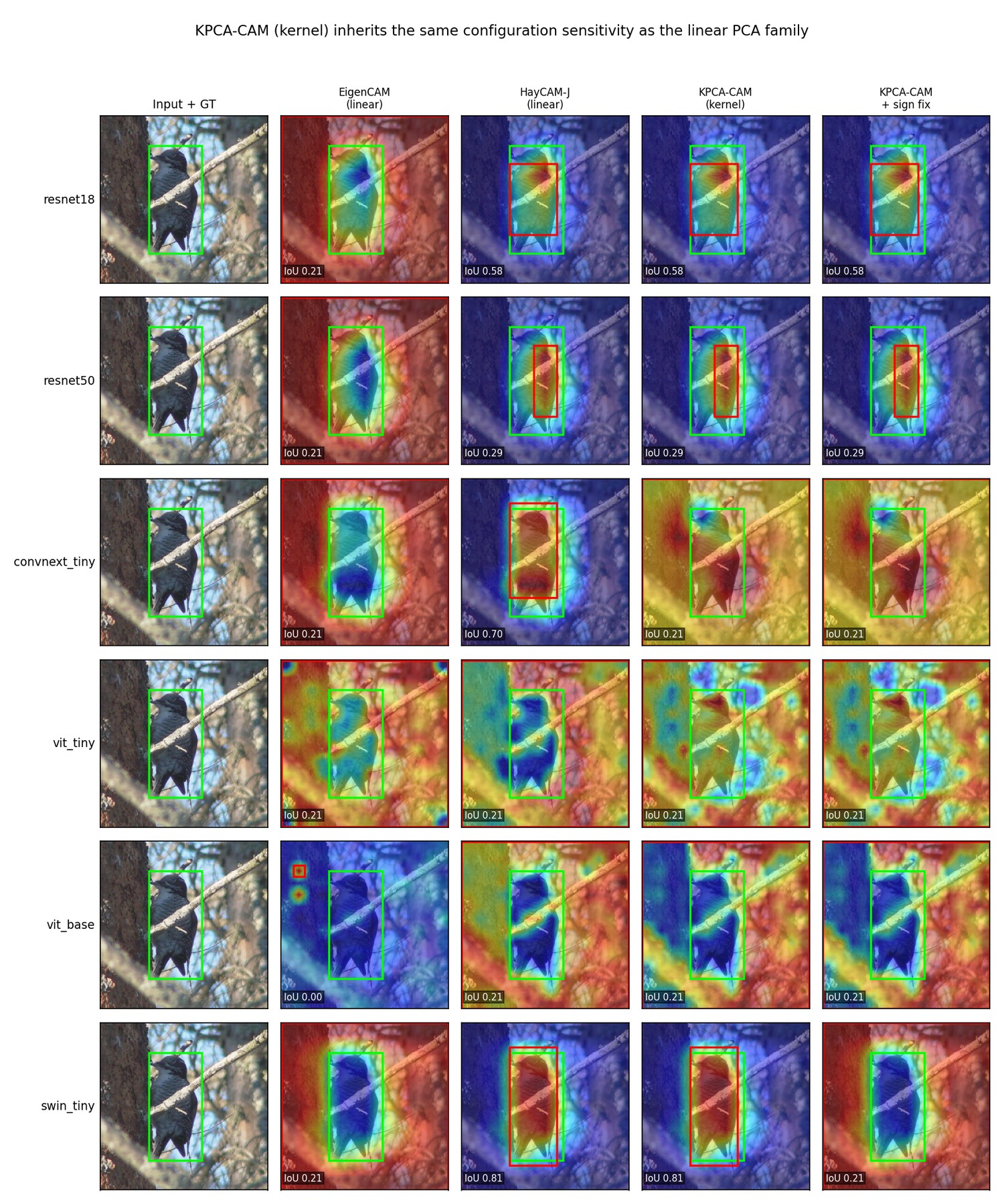}
\caption{KPCA-CAM (kernel PCA) alongside the linear PCA family on one CUB image
across six backbones. Columns: input with GT box, EigenCAM, HayCAM-J, KPCA-CAM,
and KPCA-CAM with the sign fix. The kernel variant is as sensitive to centering
and sign as the linear family, and its ranking is likewise decided by the
backbone.}
\label{fig:kpca}
\end{figure}

KPCA-CAM inherits both dependencies. It is configuration-sensitive to the same
degree as the linear family: in the full-set ablation on ResNet-18 the sign fix
moves it from $0.396$ to $0.249$ (the sweep's $0.361$ in Table~\ref{tab:sweep}
is the same no-sign-fix setting on the $500$-image subsample), and on ViT-Base
from $0.566$ to $0.422$---the same directions and a
comparable magnitude as the linear methods. Its ranking against the linear
methods is again backbone-dependent (Table~\ref{tab:sweep}): it is best on
DeiT-Small and ViT-Base and mid-ranked elsewhere. The centering $\times$ sign
ablation on ResNet-18 shows the same pattern as the linear family:
no-centering+raw scores $0.396$, per-image-centering+raw $0.373$, and forcing
the channel-sum sign degrades both ($0.283$ and $0.249$). Figure~\ref{fig:kpca}
shows the maps directly. The conclusion does not depend on the choice of linear
reduction: the kernel trick changes the map, but not the fact that centering and
sign decide the outcome.

\subsection{Can multi-scale fusion restore a stable recipe?}
\label{sec:fusion}

Everything so far is single-scale: the map comes from one feature map, the last
stage. A natural way to make PCA localization more robust is to fuse several
stages---a resolution pyramid for CNNs, a depth ensemble for plain ViTs. We test
whether fusion yields a recipe that is stable across backbones, metrics and
thresholds, and whether it generalizes beyond CUB. We fuse the last three
usable stages, each reduced to its centered first component and normalized to
$[0,1]$, with four operators: \emph{mean}, element-wise \emph{max},
\emph{median}, and \emph{sign-align}, which flips each stage's sign to agree with
the deepest stage before averaging (the last stage is used as the sign
reference, since it is the single-scale baseline).

\begin{table}[t]
\centering
\caption{CUB-200-2011, mean IoU (full test split, $5{,}794$ images). Fusing the
last three stages with the right operator improves six of seven backbones over
the single-scale map (\emph{raw}); ViT-Base is the exception, where fusion
slightly trails raw. \emph{Which} operator wins depends on the backbone:
sign-align on the ResNets and Swin, max on ConvNeXt-T and the plain ViTs. Mean
fusion, the obvious default, is the worst choice for ViTs (ViT-Tiny drops from
$0.516$ to $0.407$).}
\label{tab:fusion-cub}
\small
\begin{tabular}{lccccc}
\toprule
Backbone & raw & mean & max & sign-align & best \\
\midrule
ResNet-18     & $0.469$ & $0.506$ & $0.517$ & $\mathbf{0.519}$ & sign-align \\
ResNet-50     & $0.463$ & $0.535$ & $0.520$ & $\mathbf{0.568}$ & sign-align \\
ConvNeXt-T    & $0.478$ & $0.509$ & $\mathbf{0.531}$ & $0.513$ & max \\
ViT-Tiny      & $0.516$ & $0.407$ & $\mathbf{0.518}$ & $0.490$ & max \\
DeiT-Small    & $0.519$ & $0.509$ & $\mathbf{0.538}$ & $0.504$ & max \\
ViT-Base      & $\mathbf{0.574}$ & $0.562$ & $0.555$ & $0.565$ & raw \\
Swin-Tiny     & $0.476$ & $0.535$ & $0.508$ & $\mathbf{0.591}$ & sign-align \\
\bottomrule
\end{tabular}
\end{table}

Table~\ref{tab:fusion-cub} shows the result. Fusion helps, but the operator
matters more than the fusion itself: \emph{max} beats the single-scale map on six
of seven backbones and \emph{sign-align} on four, while \emph{mean} collapses the
plain ViTs (ViT-Tiny $0.516 \to 0.407$) because averaging a $14\times14$ grid
with itself at several depths only blurs the map. This already warns that
``fusion helps'' is too coarse: the choice of aggregation is itself a
configuration knob of the same kind we have been isolating.

\paragraph{The CUB winner does not transfer to VOC.} We repeat the study on
Pascal VOC 2007 (Table~\ref{tab:fusion-voc}). The ranking changes. On VOC the
\emph{max} operator is the best or near-best fusion on six of seven backbones,
while \emph{mean} fusion becomes \emph{negative} on average (ResNet-18
$0.444 \to 0.422$; ViT-Tiny $0.432 \to 0.317$). The sign-align operator, which
was the CUB winner, loses most of its edge. Across the two datasets both
\emph{max} and \emph{sign-align} have a positive average delta over \emph{raw},
but \emph{max} is the more consistent and the more threshold-stable of the two,
while \emph{mean} is negative on average on VOC. A recipe selected on CUB does
not survive the dataset change---the same lesson as for the method ranking
itself.

\begin{table}[t]
\centering
\caption{Pascal VOC 2007, mean IoU ($4{,}952$ images). The CUB winner does not
transfer: on VOC \emph{max} fusion is best or near-best on six of seven
backbones, while \emph{mean} fusion turns negative (ResNet-18, ViT-Tiny). Both
\emph{max} and \emph{sign-align} have a positive average delta over \emph{raw}
across the backbones in both datasets, but \emph{max} is the larger and more
consistent of the two.}
\label{tab:fusion-voc}
\small
\begin{tabular}{lccccc}
\toprule
Backbone & raw & mean & max & sign-align & best \\
\midrule
ResNet-18     & $0.444$ & $0.422$ & $\mathbf{0.462}$ & $0.434$ & max \\
ResNet-50     & $0.404$ & $0.431$ & $0.447$ & $\mathbf{0.464}$ & sign-align \\
ConvNeXt-T    & $0.417$ & $0.431$ & $\mathbf{0.466}$ & $0.437$ & max \\
ViT-Tiny      & $\mathbf{0.432}$ & $0.317$ & $0.423$ & $0.414$ & raw \\
DeiT-Small    & $0.425$ & $0.429$ & $\mathbf{0.475}$ & $0.414$ & max \\
ViT-Base      & $0.456$ & $0.460$ & $\mathbf{0.475}$ & $0.455$ & max \\
Swin-Tiny     & $0.443$ & $0.445$ & $\mathbf{0.481}$ & $0.475$ & max \\
\midrule
Mean $\Delta$ & --- & $-0.012$ & $+0.030$ & $+0.010$ & \\
\bottomrule
\end{tabular}
\end{table}

\paragraph{Fusion does not rescue small objects.} Because VOC has real small
objects, it also lets us test the most common motivation for multi-scale
fusion---that a finer grid helps small objects. We stratify by ground-truth box
area. On VOC, mean fusion \emph{hurts} small objects on five of seven backbones
(e.g.\ ResNet-50 $0.114 \to 0.064$); the positive deltas, where they exist, are
concentrated on \emph{large} objects (ResNet-50 $+0.064$, Swin $+0.026$ on large
objects). On CUB the same holds: the gain is largest on large objects, and CUB
has only $6$ small-object images to begin with. Fusion therefore does not act as
the small-object remedy it is often assumed to be; on these two datasets it
mostly sharpens large-object maps. One caveat applies: because we score the
largest box in each image, a small box is evaluated only when it happens to be
the largest object present, so these bins characterize the maps on
predominantly-small scenes rather than isolating isolated small objects.

\begin{figure}[t]
\centering
\includegraphics[width=0.9\linewidth]{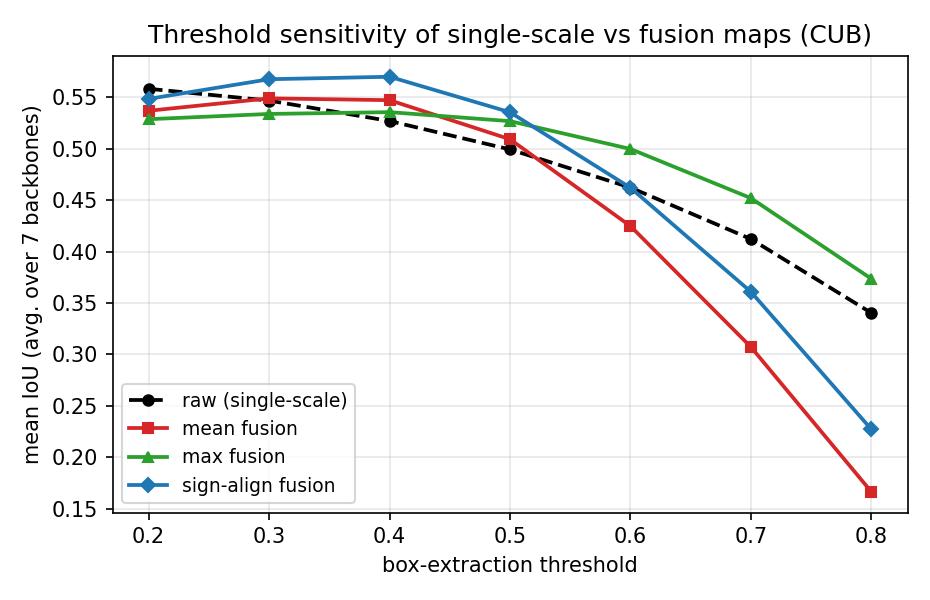}
\caption{Mean IoU versus box threshold for the single-scale map and the three
fusion operators, averaged over the seven CUB backbones. \emph{Max} is flat and
survives the strict threshold; \emph{mean} rises slightly then collapses. The
ranking of operators is not threshold-invariant.}
\label{fig:thr}
\end{figure}

\paragraph{Threshold and metric sensitivity.} Finally we sweep the box threshold
from $0.2$ to $0.8$ (Figure~\ref{fig:thr} and Table~\ref{tab:thr}). The ranking
of operators is not threshold-stable, but the operators differ sharply in
\emph{stability}: across thresholds, \emph{max} has the smallest mean spread
($0.162$) and the highest mean IoU at the strictest threshold ($0.374$ at
$0.8$), whereas \emph{mean} has the largest spread ($0.383$) and collapses to
near zero at high thresholds (ViT-Tiny $0.009$). \emph{Sign-align} peaks at
intermediate thresholds (best at $0.4$, $0.570$) and falls off quickly, so it
leads at the moderate thresholds but not at the strict ones. Under MaxBoxAccV2
and GT-known Loc (Table~\ref{tab:fusionmetric}) the picture is the same:
\emph{max} is the most threshold-robust operator and also improves mean IoU
($0.499 \to 0.527$), but it has the \emph{worst} MaxBoxAccV2 (it spreads the
box). \emph{Sign-align} is the only fusion that improves mean IoU ($0.499 \to
0.536$) \emph{while} holding MaxBoxAccV2 and GT-known Loc close to the
single-scale map. The choice of operator, like the choice of sign rule, is a
configuration decision that the metric and threshold can each flip.

\begin{table}[t]
\centering
\caption{Threshold sensitivity, mean IoU across the box threshold. \emph{Max} is
the most stable operator (smallest spread, highest score at the strict $0.8$
threshold); \emph{mean} is the most fragile and collapses at high thresholds.
Values are means over the seven CUB backbones.}
\label{tab:thr}
\small
\begin{tabular}{lcccccccc}
\toprule
Variant & $0.2$ & $0.3$ & $0.4$ & $0.5$ & $0.6$ & $0.7$ & $0.8$ & spread \\
\midrule
raw         & $0.558$ & $0.547$ & $0.527$ & $0.499$ & $0.462$ & $0.412$ & $0.340$ & $0.218$ \\
mean        & $0.537$ & $0.549$ & $0.547$ & $0.509$ & $0.425$ & $0.307$ & $0.166$ & $0.383$ \\
max         & $0.529$ & $0.534$ & $0.536$ & $0.527$ & $0.500$ & $0.452$ & $0.374$ & $\mathbf{0.162}$ \\
sign-align  & $0.549$ & $0.568$ & $0.570$ & $0.536$ & $0.462$ & $0.361$ & $0.227$ & $0.343$ \\
\bottomrule
\end{tabular}
\end{table}

\begin{table}[t]
\centering
\caption{Alternative localization metrics, means over the seven CUB backbones.
Both \emph{max} and \emph{sign-align} improve mean IoU, but \emph{max} has the
worst MaxBoxAccV2 (it spreads the box), whereas \emph{sign-align} keeps
MaxBoxAccV2 and GT-known Loc close to the single-scale map.}
\label{tab:fusionmetric}
\small
\begin{tabular}{lccccc}
\toprule
Variant & mean IoU & MBA@$0.3$ & MBA@$0.5$ & MBA@$0.7$ & GK@$0.5$ \\
\midrule
raw         & $0.499$ & $0.875$ & $0.631$ & $0.304$ & $0.729$ \\
mean        & $0.509$ & $0.853$ & $0.582$ & $0.285$ & $0.708$ \\
max         & $0.527$ & $0.829$ & $0.541$ & $0.262$ & $0.636$ \\
sign-align  & $\mathbf{0.536}$ & $0.873$ & $0.623$ & $\mathbf{0.321}$ & $\mathbf{0.730}$ \\
\bottomrule
\end{tabular}
\end{table}

\paragraph{Summary.} Multi-scale fusion is not a shortcut past the configuration
problem. Its benefit depends on the operator, the metric and the dataset, and the
operator that wins on CUB does not win on VOC. The most consistently positive and
stable operator---element-wise \emph{max}---is a more robust
default than single-scale PCA, but it is a default, not a law: it trades mean IoU
for a worse MaxBoxAccV2 and does not help small objects.

ViT-Base has the best classifier ($0.77$ test accuracy) but localizes worse
than Swin-Tiny, whose classifier is weaker ($0.61$). A stronger classifier does
not imply a better PCA map---consistent with the maps being a property of the
feature geometry, not of the head.

% ===========================================================================
\section{Discussion}
\label{sec:discussion}

\paragraph{Why the ordering is configuration-dependent.} EigenCAM and HayCAM-J
differ only in centering and in the sign of one principal component. Centering
changes which direction is ``first,'' and the sign is arbitrary unless
explicitly fixed. Both choices interact with the backbone: on ReLU'd CNN
features the raw component is often already object-favoring, so a sign fix can
flip it onto the background; on ViT features the raw sign is more often
reversed, so a fix helps. The separation observed on ResNet-18 therefore
reflects the specific (backbone, preprocessing, sign) triple rather than a
general ordering of the two methods, and it can even change direction when the
``last feature map'' is defined differently.

\paragraph{Implications for reported numbers.} A localization number without a
stated sign rule, centering choice, layer and box threshold is hard to
reproduce. Our ablation shows these choices can move mean IoU by more than the
``method separation'' they are meant to measure.

\paragraph{Implications for the family.} Centering and the sign rule are both
large levers, of comparable magnitude, and neither has a uniformly better
setting: which one helps depends on the backbone. The number of components is
the one choice with a clear default---$k=1$ is best on every backbone we
tested. There is no single member of the family that dominates across backbones;
the strongest map is a per-backbone configuration, not a fixed method.

\paragraph{Limitations.} We evaluate the linear PCA maps and the fusion study on
the full test splits of both datasets, so those aggregate numbers are stable;
the KPCA-CAM column of the sweep is computed on a fixed $500$-image subsample for
runtime, and is therefore indicative rather than directly comparable to the
full-split linear numbers in the same table. The limitation is coverage, not
sampling.
We use two datasets
(CUB and VOC); both are object-centric, and neither is a large-scale benchmark,
so the absolute numbers are less important than the cross-dataset change in
ranking. Our fusion study fixes the number of fused stages at three and fuses
only the last stages; other stage subsets are not explored. We compare within
the PCA family and do not run external object-discovery baselines such as LOST
or TokenCut. None of these changes the core finding, which is a
property of the \emph{comparison} rather than of a single number.

% ===========================================================================
\section{Conclusion}
\label{sec:conclusion}

We asked what decides a training-free PCA localization map, using the
HayCAM--EigenCAM separation on
CUB-200-2011 as the entry point. The separation is not a property of the
methods. Under one protocol, with
the design choices exposed, the ordering changes across seven backbones:
EigenCAM is ahead on the ResNets and Swin, HayCAM on DeiT-Small and ViT-Base,
and the two are ties on ConvNeXt-Tiny and ViT-Tiny. The deciding factors are the
sign rule and the centering choice, both of
which are usually left implicit; more components reduce localization on
every backbone. The kernel-PCA variant shares the same sensitivity, so the
finding is not specific to the linear reduction. Multi-scale fusion, tested on
CUB and Pascal VOC, does not remove the dependence: the aggregation that wins on
one dataset does not win on the other, and element-wise \emph{max} is the most
consistently positive and threshold-stable operator. We
recommend that future PCA localization results state their sign rule, centering,
layer and threshold. The contribution is not that one method ranks above
another, but that the map is decided by its configuration---a lesson that
applies to CAM evaluations broadly.

% ===========================================================================
\section*{Reproducibility Statement}
All methods are training-free and use frozen, ImageNet-pretrained backbones from
\texttt{timm}, so every result depends only on the stated configuration and the
public datasets (CUB-200-2011 and Pascal VOC 2007). Each reported number
corresponds to exactly one configuration, given in the table caption or text, so
that every result can be re-derived from the described protocol.

\end{document}